\documentclass[pdflatex,sn-mathphys-num, Numbered]{sn-jnl}
\usepackage{graphicx}%
\usepackage{multirow}%
\usepackage{amsmath,amssymb,amsfonts}%
\usepackage{amsthm}%
\usepackage{mathrsfs}%
\usepackage[title]{appendix}%
\usepackage{xcolor}%
\usepackage{textcomp}%
\usepackage{manyfoot}%
\usepackage{booktabs}%
\usepackage{tabularx}%
\usepackage{algorithm}%
\usepackage{algorithmicx}%
\usepackage{algpseudocode}%
\usepackage{listings}%

\begin{document}

\title[Article Title]{Transparent Earth: A Foundation Model that Speaks Darwin's Subsurface Dialects}


\author[1]{\fnm{Christopher W.} \sur{Johnson}}
\author[1]{\fnm{Sandro} \sur{Malusà}}
\author[1]{\fnm{Pablo} \sur{Lara}}
\author[1]{\fnm{Bharat} \sur{Srikishan}}
\author[1]{\fnm{David} \sur{Coblentz}}
\author[1]{\fnm{Earl} \sur{Lawrence}}
\author[1]{\fnm{Nathan A.} \sur{DeBardeleben}}
\author[1]{\fnm{Hari} \sur{Viswanathan}}
\author*[1]{\fnm{Daniel} \sur{O'Malley}}\email{omalled@lanl.gov}

\affil[1]{\orgname{Los Alamos National Laboratory},
\orgaddress{\city{Los Alamos}, \state{New Mexico},
\postcode{87545}, \country{USA}}}


\abstract{
Subsurface geoscientists regularly apply machine learning for regional or task-specific applications, however, many applications require a global- or multi-task subsurface model.
While other fields have moved toward foundation models, building a single global model that can compete with specialized models on the regions and tasks they were developed for remains a challenge in subsurface geoscience.
We address this challenge with Transparent Earth (TE), a global foundation model for Earth's subsurface that performs over 200 tasks. 
Inspired by Darwin's description of the geological record as a history written in changing dialects, TE learns to translate between the many modalities in subsurface data, providing a new approach to understanding and predicting Earth's subsurface properties.
The performance of TE is demonstrated using seven different evaluations spanning geothermal energy, oceanic bathymetry, and lithology, matching or outperforming region- and task-specific models developed specifically for those applications.  
TE achieves this with only 7 million trainable parameters by learning to interpret information provided in-context, not memorizing the multimodal properties -- a contrast with large language models which must both memorize facts and interpret them.
The design choices that make this possible are a global, multimodal approach that brings together previously siloed subsurface datasets, the use of nearby observations of many modalities in-context at inference time to inform predictions at each query location, and text-based modality embeddings that allow the model to identify the information most relevant to each prediction with the capability of scaling to many data types.
Combining data across multiple disciplines with the ability to incorporate new modalities is a new paradigm for exploring subsurface geoscience questions.
}




\maketitle

\section*{Introduction}
\begin{quote}
``I look at the natural geological record, as a history of the world imperfectly kept, and written in a changing dialect.''
\hfill --- Charles Darwin \citep[p.~310]{darwin1859origin}
\end{quote}

Guided by Darwin's metaphor, the central challenge for building a foundation model of the Earth's subsurface is translating the ``changing dialect'' embedded in the abundant but heterogeneous datasets into comprehensible insight across scientific disciples that interpret the subsurface.  
Advances in Earth-observation systems have produced increasingly large and diverse geoscientific data resources, including satellite imagery, seismic waveforms, geochemical analyses, geological maps, borehole measurements, and geodetic observations \citep{Bergen_Science_2019, Karpatne_IEEETKDE_2019}.
Yet, foundation models for the Earth  \citep{zhu2026foundations} have largely focused on atmospheric and climate modeling \citep{lam2023learning,bodnar2025foundation,rasp2026weathernext} and satellite observations of the Earth's surface \citep{brown2025alphaearth,feng2026tessera}, with foundation models for the subsurface not fully developed \cite{Laurenti_JGR_2026}.
Subsurface data differ substantially in spatial coverage, sampling density, physical units, uncertainty, and relationship to any given subsurface quantities of interest, reminiscent of Darwin's view.

Subsurface characterization has traditionally relied on interpolation or extrapolation of individual measurement types from sparse observations. 
Such approaches have been highly effective within a single data domain, but they typically do not use the full information available from complementary observations or explicitly learn cross-modal relationships. 
This limitation is especially consequential in poorly sampled regions, where a target measurement may be unavailable even though informative contextual data such as surface geology, gravity, seismic structure, or heat-flow observations exist nearby or at broader spatial scales \citep{Lajaunie_MathGeo_1997, Grose_JSG_2019}.

The transformation from data scarcity to data abundance has not yet been fully realized in subsurface applications.
Global seismographic networks provide extensive archives of continuous waveform data and derived products \citep{Davis_PESS_2024}. 
Geochemical databases organize rock and mineral analyses \citep{Lehnert_GGG_2000}. 
Satellite systems provide repeated, spatially extensive observations of the Earth’s surface \citep{Wulder_RSoE_2016}. 
Despite the increase in available observational data,these resources are generally collected, curated, modeled, and analyzed independently. 
Transformer-based learning provides a promising framework for combining heterogeneous observations because it can encode variable-sized context sets and learn relationships among distinct data types \citep{Vaswani_NeurIPS_2017, Dosovitskiy_ArXiv_2020}. 
Applying these methods to global geoscience remains a challenge since observations are irregularly distributed on a sphere, modalities span many physical scales and units, and the relevant relationships may vary across tectonic and geological settings \citep{Santos_NMI_2023}.

\begin{figure}[tbp]
    \centering
    \includegraphics[width=0.85\textwidth]{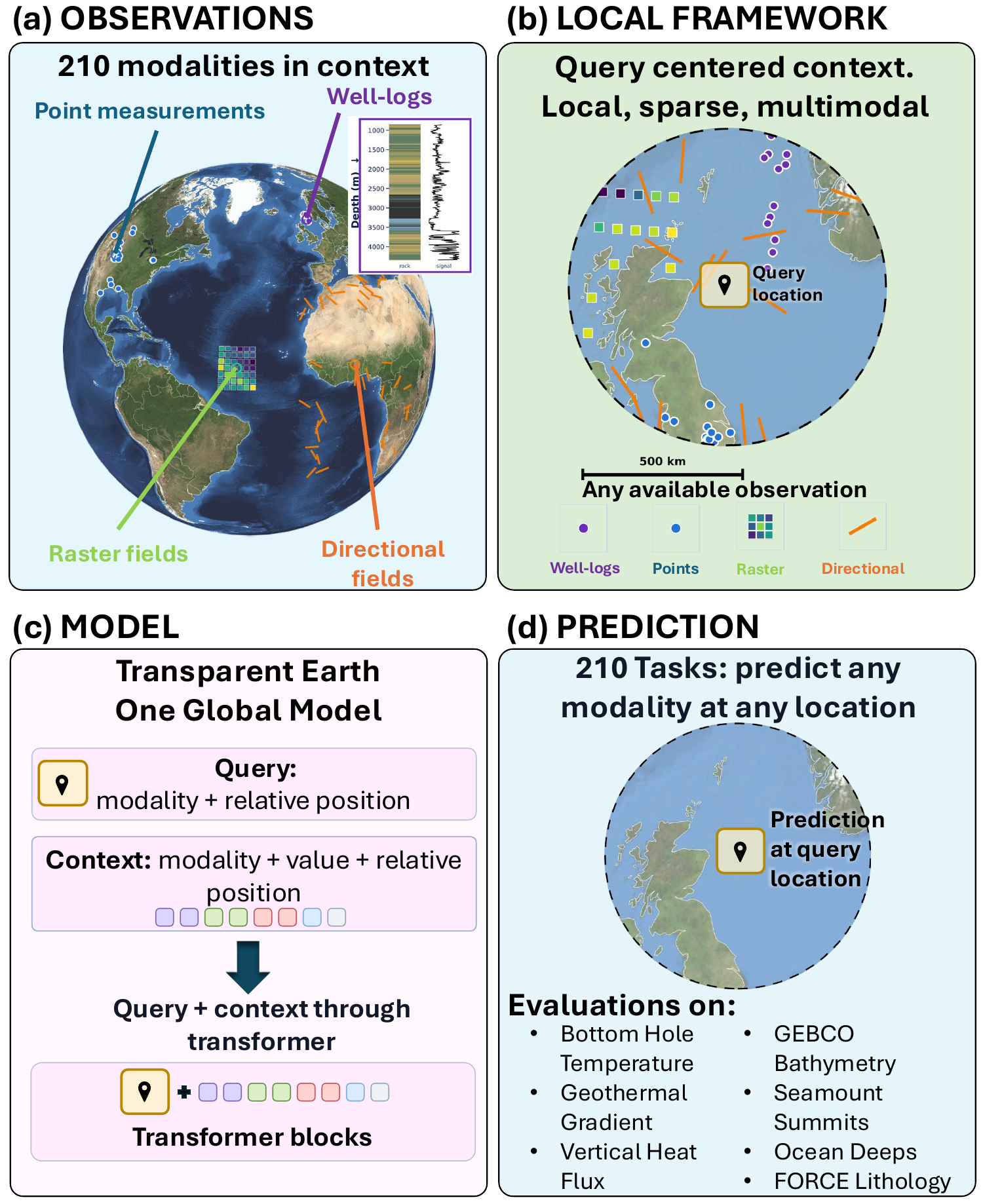}
    \caption{Transparent Earth is a unified global model for subsurface predictions.
    (a) Observations from 210 geoscience modalities that include point measurements, well logs, raster fields, and directional observations. 
    (b) Local framework assembles query-centered context from available observations allowing measurements collected for different purposes to inform the target prediction.
    (c) Model processes the query and contextual observations using their values, modality identities, and relative spatial positions.
    (d) Predictions are available for any of the 210 modalities at new locations with examples shown for geothermal properties, oceanic bathymetry, and lithology application-specific benchmarks. 
    }
    \label{fig:overview}
\end{figure}

Early development of Transparent Earth (TE) utilized a transformer-based Senseiver model \citep{Santos_NMI_2023} that fused geographically distributed observations from eight modalities into a shared latent representation \citep{Mazumder_ArXiv_2025}.  
The encoder combined coordinate-based positional encodings with text-derived modality embeddings, while a decoder used location and task queries to reconstruct any of the represented modalities at new locations. 
The Senseiver global-context design revealed the importance of local-context and data augmentation to make accurate predictions in regions where a modality was not seen during training \citep{Omalley_ArXiv_2026}.
From that discovery, In-Context Earth \citep{Omalley_ArXiv_2026} incorporated improved in-context learning and uncertainty quantification with text encoding of modality classes and metadata to demonstrate the robustness of predicting subsurface temperatures.
TE extends In-Context Earth by bringing observations from multiple geoscience disciplines into the context of each prediction and using a single model for both classification and regression tasks (Fig.~\ref{fig:overview}).
In doing so, TE extends the query-driven, multimodal framework to 210 geoscientific modalities spanning distinct measurement types, spatial resolutions, geographic distributions, and degrees of uncertainty (Table S1).  
Given a query location and a variable set of contextual observations, TE integrates information across modalities while accommodating missing, sparse, and unevenly distributed data. 
The model uses nearby observations from multiple modalities to learn transferable relationships among observations, including associations among crustal stress, seismic structure, gravity, lithology, bathymetry, and temperature.

Testing the multi-discipline functionality of TE requires aggregating domain specific benchmark data sets.
Here the goal is to evaluate TE for multimodal applications across multiple scientific disciplines.
Data sets are selected for three application-specific case studies that are carried out in settings where a published reference model exists. 
We use these as a benchmark to evaluate the quality of TE trained as one global model.
Illustrative examples are provided for oceanic bathymetry along the Ninety East Ridge \citep{Sandwell_JGRSE_2026, Nilsson_JGRSE_2026}, lithology prediction in North Sea wells \citep{Carvalho_MG_2026, Dischington_FORCE_2020}, and borehole-temperature prediction and uncertainty calibration at The Geysers Geothermal field \citep{Blackwell_NRR_2006, Aljubran_GE_2024}.
For each benchmark, we compare TE with architecture-matched models trained using the target modality alone. 
We evaluate whether this expanded multimodal representation improves predictions.

These experiments test whether multimodal context provides predictive constraints beyond those available from the target modality alone, particularly where direct measurements are sparse.
Additionally, we assess whether TE behavior is consistent with geophysical understanding. 
A North American crustal stress orientation \citep{Rajabi_WSM_2025} analysis uses controlled metadata and modality ablations to examine how contextual information changes predicted stress patterns. 
Together, these analyses evaluate both the predictive value of multimodal inference and the extent to which its learned cross-modal relationships yield scientifically credible subsurface interpretations.

\section*{Results}
\subsection*{Multimodal inference for Earth science}
Three coupled aspects of the TE support multimodal inference across Earth-science datasets: a shared in-context representation of heterogeneous observations, the selection of context based on proximity to the query location, and text-conditioned representations of modality and measurement metadata.
TE represents heterogeneous observations within a shared in-context model that can use any available modality as contextual input and predict any represented modality as the target. 
The model integrates 210 geologic, geochemical, and geophysical modalities.  
This extends the earlier in-context approach for subsurface-temperature prediction \citep{Omalley_ArXiv_2026} to queries informed by observations from multiple geoscience disciplines. 
For each query, TE receives contextual observations together with the target modality, geographic location, depth where applicable, and associated metadata, the target value at the query location is withheld.
To establish a performance baseline for the modalities, we evaluate the full test set for each modality, with up to 10,350,000 observations per modality (Table S2).  
Accuracy is reported in percent with higher values indicating better performance.
Continuous ranked probability score (CRPS) for continuous, nonperiodic modalities, and a circular CRPS for continuous periodic modalities have the indicated target units, with lower values indicating better performance.
The CRPS quantifies both ability to make accurate predictions and produce calibrated uncertainty estimates.
Underperforming in either accuracy or uncertainty results in an increased CRPS. 
We intend these baselines to serve as a point of comparison for future models on a broader set of tasks than the seven we compare here. 

The TE training procedure uses variable context compositions, including cases without observations of the target modality. 
Unless otherwise specified, evaluations use 32 contextual observations from the target modality and eight observations from each available non-target modality.  
Values from the held-out target-modality partition are excluded from context.
Complementary observations from other modalities, including those at test locations, remain available since TE is designed to predict unmeasured properties from the observations that are available at inference time.
Dataset-specific spatial, well-based, and benchmark partitions are described in Methods.

To assess how much of TE’s predictive skill comes from interpreting nearby observations, we compared TE with a version trained on the same data but given globally sampled context during both training and evaluation.
Both models were evaluated on the same held-out observations, with up to 10,000 observations per modality (Fig. S2).
Local context reduced CRPS or circular CRPS for 194 of 197 continuous modalities, with a median reduction of 41.7\%.
Classification accuracy improved for 11 of 13 modalities and was tied for the other two.
The difference was striking for GEBCO bathymetry where the P60 error increased from 66~m with local context to 652~m with global context on the same test observations.
The loss of accuracy with globally sampled context suggests that TE derives much of its predictive skill from interpreting nearby observations and that memorization of subsurface properties alone cannot explain its performance.

TE uses text-conditioned representations to encode modality identity and measurement metadata within the shared inference framework. 
Modality descriptions and observation metadata are encoded using a pretrained language model and mapped into the transformer through a shared learned projection. 
Consequently, adding a modality requires new descriptions and embeddings rather than a modality-specific encoder or prediction head. 
The same approach represents categorical candidate classes, allowing modalities with different class counts to share the model architecture. 
It also represents provenance distinctions within a modality, for example, focal-mechanism and borehole-breakout stress observations may describe the same target property but arise from different measurement processes.

We compare TE with architecture-matched models trained and evaluated using the target modality alone for three representative tasks, namely bathymetry, lithology, and bottom-hole temperature.
The single-modality models receive only observations of the property being predicted, whereas TE receives contextual observations sampled from all available modalities. 
Using identical test queries and target-modality context, multimodal TE improves the three main benchmarks we use to compare to evaluate TE (Table~\ref{tab:multimodal_benchmarks}).
The following benchmark sections examine how these gains vary with available context and assess their geological interpretation.

\begin{table}[ht]
    \centering
    \caption{Comparison of training a model to use only target-modality context compared to a model trained to use full multimodal context using identical test queries.}
    \label{tab:multimodal_benchmarks}
    \begin{tabular}{llcc}
        \hline
        Benchmark & Metric & Target-modality context & Multimodal context \\
        \hline
        GEBCO & P60 (m) & 90 & \textbf{66} \\
        FORCE lithology & Accuracy (\%) & 60 & \textbf{76} \\
        Bottom-hole temperature & MAE ($^\circ$C) & 6.1 & \textbf{3.9} \\
        \hline
    \end{tabular}
\end{table}

\subsection*{Benchmark performance}
Three examples show the oceanic bathymetry, crustal lithology, and borehole temperatures performance with a published benchmark for comparison.
Complete details on the models performance on other modalities is available in the Supplementary Information.
We focus on these applications because there are reference models, which is lacking for the majority of modalities.
The results show improved performance using TE for all seven data sets (Table~\ref{tab:benchmarks}). 
The improvements observed for bathymetry are substantial with only modest gains for lithology. 
All five TE models trained for the FORCE lithology cross-validation outperformed the published references on bottom-hole temperature and all three bathymetry benchmarks. Four of the five outperformed the geothermal-gradient reference. 
All five also outperformed the refitted AFQ heat-flow model (Table~S3). 

\begin{table*}[t]
\centering
\caption{Transparent Earth benchmark results compared with reference models. The FORCE lithology score pools held-out predictions across five well-based cross-validation folds. The other six Transparent Earth scores use the main checkpoint. Evaluation uses 32 target-modality context observations and up to eight observations from each other modality, with target values at test locations withheld from context. For vertical heat flux, we retrained the reference model using our data split and evaluated both models on the same held-out measurements.}
\label{tab:benchmarks}
\begingroup
\small
\setlength{\tabcolsep}{4pt}
\renewcommand{\arraystretch}{1.18}
\begin{tabularx}{\textwidth}{@{}X l r r@{}}
\toprule
Benchmark & Metric & Reference & \shortstack{Transparent\\Earth} \\
\midrule
Bottom-hole temperature & MAE (${}^\circ$C) & 6.4$^{a}$ & \textbf{3.9} \\
Geothermal gradient & MAE (${}^\circ$C/km) & 2.68$^{b}$ & \textbf{2.64} \\
Vertical heat flux & RMSE (mW/m$^2$) & 26.3$^{c}$ & \textbf{21.1} \\
\addlinespace[3pt]
GEBCO bathymetry & P60 error (m) & 79$^{d}$ & \textbf{66} \\
Seamount summits & P60 error (m) & 90$^{d}$ & \textbf{18} \\
Ocean deeps & P60 error (m) & 208$^{d}$ & \textbf{95} \\
\addlinespace[3pt]
FORCE lithology & Accuracy (\%)  & 72$^{e}$ & \textbf{73} \\
\bottomrule
\end{tabularx}
\par\vspace{4pt}
\begin{minipage}{\textwidth}
\footnotesize
\textit{References.} $^{a}$\citet{Aljubran_GE_2024}, $^{b}$\citet{mejia2024predicting}, $^{c}$\citet{al2022geothermal}, $^{d}$\citet{Sandwell_JGRSE_2026}, $^{e}$\citet{Carvalho_MG_2026}.
\end{minipage}
\endgroup
\end{table*}

\subsubsection*{Oceanic Bathymetry}

\begin{figure}[tbp]
    \centering
    \includegraphics[width=\columnwidth]{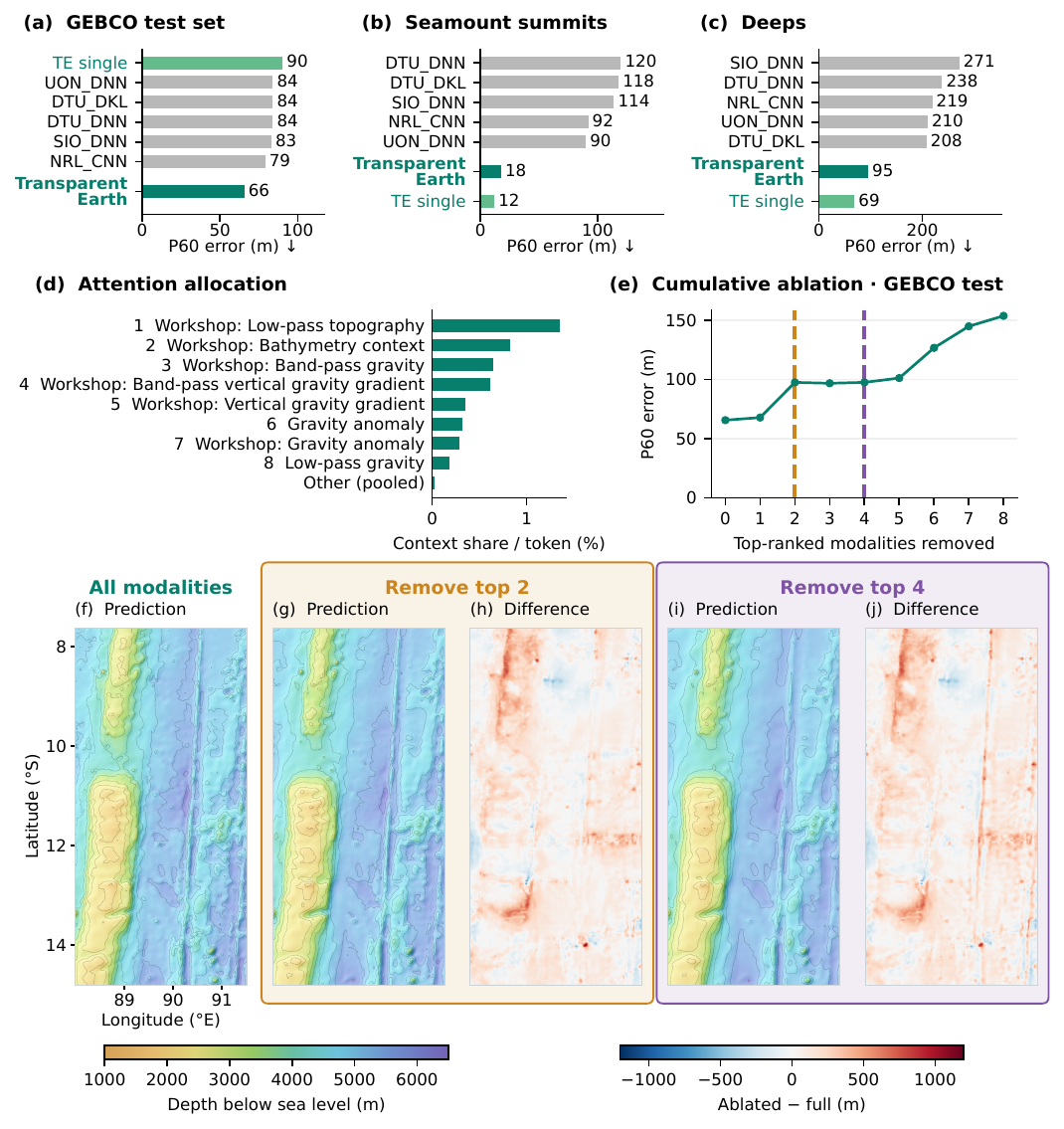}
    \caption{
    Predicted bathymetry in the Indian Ocean around Ninety East Ridge. (a--c) TE and a separately trained bathymetry-only TE model compared with five published workshop models \citep{Sandwell_JGRSE_2026}. P60 is the 60th percentile of absolute depth error. The GEBCO test sample contains locations at least 4~km from training observations. 
    (d) Attention share per context observation. 
    (e) GEBCO test error as the highest-ranked modalities are cumulatively removed from context, using the fixed ranking in (d) without replacing the removed observations. 
    (f) Full-context predicted bathymetry. 
    (g--h) Predictions and depth changes after removing low-pass topography and bathymetric observations. 
    (i--j) Predictions and depth changes after additionally removing band-pass filtered vertical gravity gradient and band-pass filtered gravity. Orange and purple guides connect these maps to the corresponding ablations in (e). Differences are ablated minus full-context depth. 
    }
    \label{fig:bathymetry}
\end{figure}

Mapping the global seafloor using TE is compared with five models developed as part of the SWOT Bathymetry workshop that is specifically studying machine learning techniques for this outstanding question \citep{Sandwell_JGRSE_2026, Nilsson_JGRSE_2026}.
The results show excellent performance with lower bathymetric errors than those reported for the five individual models (Fig.~\ref{fig:bathymetry}a--c). 
For consistency with the workshop, we measure performance using P60, the 60th percentile of absolute depth error and enforce a minimum separation of 4~km from training observations by removing locations in the supplied GEBCO test set that violate this criterion.
TE achieves 66~m on the GEBCO test set, which is the main evaluation set used by the seafloor mapping workshop, compared with the published values of 79--84~m. 
To illustrate the utility of the in-context learning, we also evaluate the model using data from the test set as context, excluding the bathymetry value at the query point.
While the model did not train on this data, it can leverage it at inference time and doing so reduces the P60 error on the test set to 10~m. 
This shows that the model can use new data not available at training time to improve its predictions, and as new bathymetric soundings are gathered, they can be used in combination with TE to make improved bathymetric maps without retraining TE.
For the seamount summit and deep-location collections that are treated as validation by the workshop teams \citep{Sandwell_JGRSE_2026}, multimodal TE achieves 18 and 95~m, compared with the published results of 90 and 208~m, respectively. 
Bathymetry-only TE achieves smaller errors of 12 and 69~m at these well-mapped locations, however, its error rises to 90~m on the GEBCO test set. 
The advantage of multimodal inference is therefore clearest when predicting away from direct bathymetric observations in the regions that are not well-mapped.

The attention allocation gives an indication of how TE selects relevant information from the 210 available modalities (Fig.~\ref{fig:bathymetry}d). 
Six of the eight highest-ranked modalities originate from the workshop, and the other two are additional gravity measurements.
This indicates TE is focusing attention on the most relevant modalities. 
Ranked by attention per context token, the leading inputs are low-pass topography, bathymetric observations, band-pass gravity, and band-pass vertical gravity gradient. 
Low-pass topography provides regional depth information, while direct observations constrain depth at surveyed locations.
The additional gravity products help constrain bathymetry between depth soundings.
The use of gravity to fill gaps in direct observations is central to the workshop methodology and its assessment of prediction uncertainty \citep{Sandwell_JGRSE_2026, Nilsson_JGRSE_2026}.
TE automatically learns to select and combine these inputs within the broader collection of data.

The TE bathymetry predictions preserve the sharp north-south fracture-zone ridge near $90.5^\circ$E while avoiding pervasive artificial roughness in the adjacent deep corridor (Fig.~\ref{fig:bathymetry}f).
This corridor is between the fracture-zone ridge and the broader Ninety East Ridge (the yellow-colored ridge on the left side of Fig.~\ref{fig:bathymetry}f).
\citet{Sandwell_JGRSE_2026} describe an ``orange peel'' texture for this area in older predictions and four of the five workshop models.
They attribute the texture to gravity-field noise, which they note can be amplified during downward continuation.
TE produces a comparatively smooth corridor while retaining the narrow ridge that was poorly resolved by pre-workshop models.
The combination matters because a useful prediction must preserve coherent geologic structures while avoiding the interpretation of gravity noise as seafloor structure.

The cumulative ablations identify how the selected modalities contribute to the predictions.
Removing the two highest-ranked modalities, low-pass topography and bathymetric soundings, increases GEBCO P60 from 66~m to approximately 98~m (Fig.~\ref{fig:bathymetry}e). 
Removing the next two modalities, band-pass gravity and band-pass vertical gravity gradient, increases P60 only slightly. 
Despite the small increase in error, the fracture-zone ridge loses much of its definition, while the broader regional bathymetry remain broadly similar (Fig.~\ref{fig:bathymetry}g--j).
The loss of ridge definition indicates a contribution of the band-pass gravity data that the global error statistics do not capture.
Removing all eight leading modalities eventually raises P60 to approximately 154~m. 
This shows the use of different contextual information provided to the model at inference time and the geological structures recovered by them.
A small change in global error can conceal substantial deterioration of an individual feature, which  in this case is the sharp fracture ridge.

\subsubsection*{Lithology}
\begin{figure}[tbp]
    \centering
    \includegraphics[width=\columnwidth]{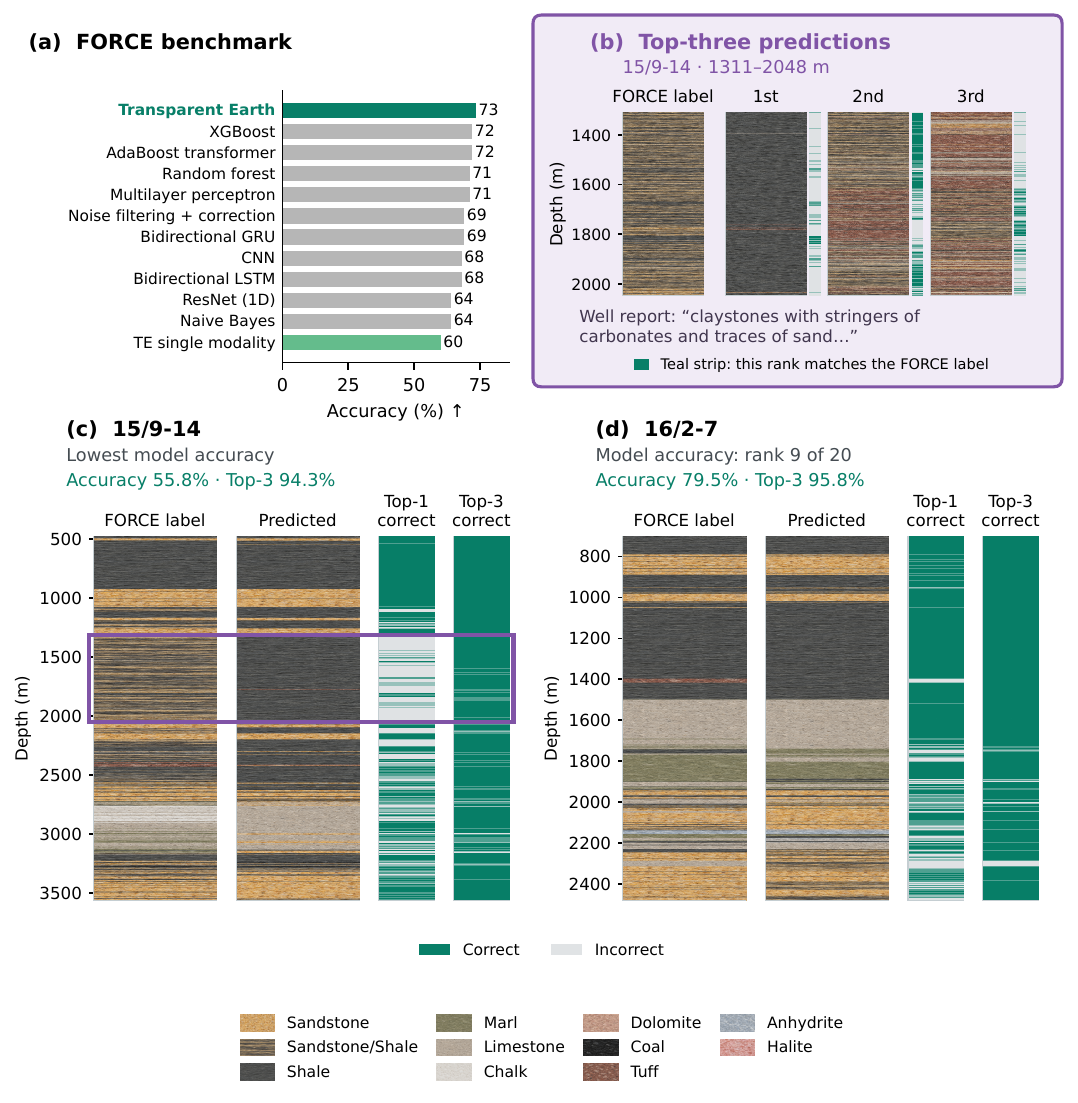}
    \caption{Lithology prediction in Norwegian North Sea wells.
    (a) Accuracy for TE, a separately trained lithology-only TE model, and the ten classifiers \citep{Carvalho_MG_2026}. 
    TE accuracy pools predictions from five-fold cross-validation. The target-only score (60\%) and well examples use the 20-well FORCE test set from fold 1, on which multimodal TE achieves 76\% (Table 1), whereas the 73\% score is pooled across five folds.
    (b) FORCE labels and the three most probable classes at each sampled depth in the 1311--2048~m interval of well 15/9-14, for which TE has lowest accuracy among all wells from the FORCE competition test set.  
    The narrow teal strip beside each prediction marks agreement of that individual rank with the FORCE label. The completion-report excerpt describes a claystone-dominated interval \citep[p.~11]{Statoil_Statoil_nd}, providing geological context for TE's predominantly shale predictions. Matching purple outlines connect the enlarged interval to (c). (c,d) FORCE labels, predicted lithology, top-1 agreement, and top-3 agreement for wells 15/9-14 and 16/2-7. Teal indicates agreement and grey indicates disagreement. Top-3 agreement means that the FORCE label appears among the three most probable classes. Test-well lithology labels are withheld from context, while measured well logs and other modalities remain available.}
    \label{fig:lithology}
\end{figure}

Lithology predictions are performed with well-log data from the Norwegian North Sea wells using 10 lithology benchmark models \citep{Carvalho_MG_2026}.
The best benchmark models are primarily tree-based ensembles, with deep learning attempts under performing in the published comparison \citep{Carvalho_MG_2026}.
We use the same four well-log types: gamma ray, bulk density, neutron porosity, and compressional-wave transit time.
Following the same approach, we evaluate TE using five-fold cross-validation to align with the evaluation protocol of \citet{Carvalho_MG_2026}. 
Each fold uses a separately trained TE model and predictions are made only for excluded well observations from the training and validation data.
TE achieves 73\% accuracy compared with 72\% for their best-performing models, XGBoost and the AdaBoost transformer ensemble (Fig.~\ref{fig:lithology}a).
TE demonstrates a flexible deep learning design that can adapt to this specific application. 
Using a similar dataset from a competition that evaluated a ten-well private test set for more than 2,200 submissions \citep{Dischington_FORCE_2020}, TE achieves 79\% accuracy, within the 78--80\% range reported for the six leading entries.  
To our knowledge, TE is the first neural network to reach this accuracy range on the original blind test set with the well-log inputs restricted to \citet{Carvalho_MG_2026} four log types, excluding the other well logs and the Norwegian Petroleum Directorate lithostratigraphy that was included in the competition training data.
Within TE, the benefit of multimodal inference is substantial. 
On the 20-well FORCE competition test set, the separately trained lithology-only model achieves 60\% accuracy and the multimodal model achieves 76\%, an improvement of 16\%. 
Note that the single modality model uses only one fold, so we compare the multimodal TE score on that fold for this purpose. 
The multimodal TE scores on the other folds range from 70\% to 75\%. 

In the context of these benchmark scores, it must be noted that a geologically sound lithology prediction can still be scored as an error.
Lithology encompasses variations in grain size, composition, and bedding that a single class label cannot fully preserve \citep{Lazar_JSR_2015}, and assigning mixed rocks to discrete classes requires interpretive judgment \citep{Dischington_FORCE_2020}.
The 1311--2048~m interval in well 15/9-14 illustrates this limitation.
FORCE predominantly labels this interval sandstone/shale, whereas TE predominantly predicts shale with sandstone/shale usually as the second or third most likely lithology (Fig.~\ref{fig:lithology}b,c). 
The original completion report describes the interval as ``claystone with stringers of carbonates and traces of sand, glauconite, pyrite and shell fragments,'' and further characterizes the claystone as silty to very silty in parts \citep[p.~11]{Statoil_Statoil_nd}.
This description provides independent geological support for the primary classification of shale.
The dominant reported lithology in the original well report is claystone, with additional constituents that complicate its assignment to a single benchmark category.

Disagreement with benchmark labels can also expose labeling errors.
In well 16/2-7, the FORCE organizers investigated an interval at approximately 2285--2310~m that was labeled limestone but consistently classified as mostly sandstone by the leading competition models. TE most frequently predicted sandstone/shale in that interval (Fig.~\ref{fig:lithology}d). 
They traced the limestone assignment to an incorrect symbol on the mud log.
A core from that interval was instead found to consist of ``a lovely conglomerate and breccia'' \citep[p.~8]{Dischington_FORCE_2020}.
These examples illustrate two distinct challenges in evaluating lithology predictions; interpretive choices when simplifying heterogeneous rocks into classes and errors in the reference interpretation itself. 
Examining model predictions alongside original geological observations helps to contextualize ostensibly incorrect predictions and identify interpretations that might be in need of reassessment.

\subsubsection*{Geothermal}
\begin{figure}[tbp]
    \centering
    \includegraphics[width=\columnwidth]
    {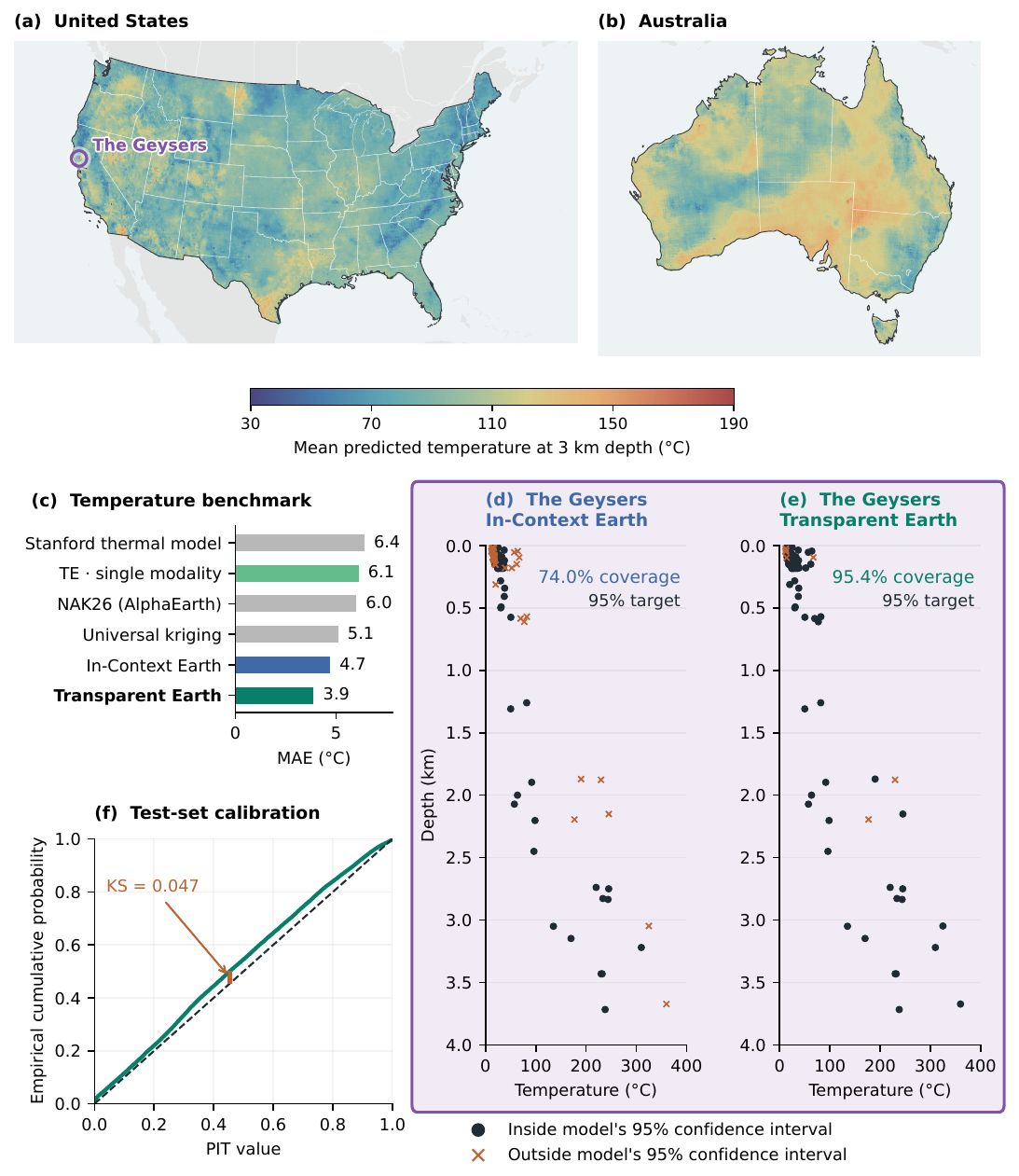}
    \caption{Temperature prediction across continental and geothermal-field scales. (a,b) TE predictive mean temperature at 3~km depth in the contiguous United States and Australia. (c) Mean absolute error for TE, a separately trained temperature-only TE model, and published temperature benchmarks \citep{Aljubran_GE_2024, Nakata_ArXiv_2026, Omalley_ArXiv_2026}. Different models have slightly different test splits with TE having the most challenging split (1 degree held out blocks). (d,e) Observed temperature versus depth around The Geysers, with each observation classified by whether it falls within the central 95\% predictive interval from In-Context Earth or TE. Dark circles indicate observations inside the interval and orange crosses indicate observations outside it. Coverage is 74.0\% for In-Context Earth and 95.4\% for TE, compared with a target of 95\%. These panels illustrate observations near The Geysers, not a single depth profile. (f) Calibration on all 30,241 US observations in the TE test split. The empirical cumulative distribution of probability integral transform (PIT) values is compared with the uniform reference, shown as a dashed diagonal. The orange vertical segment marks the maximum absolute gap, giving a Kolmogorov--Smirnov statistic of 0.047.} 
    \label{fig:geothermal}
\end{figure}

Temperature maps are produced globally using TE and shown for the continental US and Australia (Fig. \ref{fig:geothermal}a,b)
The performance is reported using borehole-temperature benchmarks, with the capability of correctly predicting in regions where the temperature measurements are withheld from training and inference context.
TE achieves a MAE of $3.9\,^\circ$C, compared with $6.4\,^\circ$C for the Stanford Thermal Model \citep{Aljubran_GE_2024}, $6.0\,^\circ$C for NAK26's AlphaEarth-based model \citep[Fig.~2d]{Nakata_ArXiv_2026}, and $4.7\,^\circ$C for In-Context Earth \citep{Omalley_ArXiv_2026} (Fig.~\ref{fig:geothermal}c). 
These results reduce error by 39.3\% relative to Stanford and 17.4\% relative to In-Context Earth. 
Universal kriging also has higher errors, at $5.1\,^\circ$C \citep{Omalley_ArXiv_2026}.
The separately trained temperature-only TE model achieves an MAE of $6.1\,^\circ$C, so the multimodal model reduces MAE by 36.5\% on the same test queries. 
The same TE model also outperforms specialized models built for individual geothermal tasks and regions.
Its geothermal gradient MAE in Colombia is $2.64\,^\circ$C/km, compared with $2.68\,^\circ$C/km for a machine-learning model developed specifically for Colombia \citep{mejia2024predicting}. 
Its vertical heat-flux RMSE in Africa is $21.1$\,mW/m$^2$, compared with $26.3$\,mW/m$^2$ for our refit of the African random forest model \cite{al2022geothermal}. 

For the temperature in the US, the evaluation protocols make these improvements more significant than they might first appear.
TE is evaluated on held-out $1^\circ \times 1^\circ$ geographic blocks, whereas the principal In-Context Earth and NAK26 evaluations use random splits \citep{Omalley_ArXiv_2026, Nakata_ArXiv_2026}.
We use spatial blocking to test generalization in regions excluded from training, a more demanding task than predicting on a random test split where well locations are not considered.
The Stanford model also uses spatial blocking, although its 10~km blocks are smaller than TE's blocks, which brings test data and training data in closer proximity \citep{Aljubran_GE_2024}.
The choice of context modalities also influences the model's ability to predict temperature.
Withholding temperature data from the test set removes some of the most informative observations, while including same-well geothermal gradient, heat flow, or thermal conductivity improves predictions.
We varied two choices independently for each geothermal benchmark, whether to include other test observations of the target modality and whether to include same-well information, always withholding the query observation itself.
Across the four context settings for each geothermal benchmark, TE matched or outperformed the reference scores in all 12 comparisons (Tables~S4–S6).
Withholding both test temperatures and same-well information still yields a MAE of 4.6 $^\circ$C, below all four published reference. With both forms of context available, the MAE decreases to 3.6 $^\circ$C (Table S4).
All main-text figures and tables use our standard protocol, which excludes target-modality test observations from context while retaining test observations from other modalities.

The gain in predictive accuracy is accompanied by approximately calibrated uncertainty on the spatially held-out test data.
TE probability integral transform (PIT) distribution closely follows the uniform reference, with a Kolmogorov--Smirnov (KS) statistic of 0.047, or 4.7\% (Fig.~\ref{fig:geothermal}f). 
In-Context Earth reports a smaller value of 2.5\% under its random split \citep{Omalley_ArXiv_2026}.
Calibration measures agreement between predicted probabilities and observed frequencies, and does not improve with point-prediction accuracy \citep{Gneiting_JRSSB_2007}.
As predictions improve, the uncertainty estimates must remain consistent with the magnitude and distribution of the remaining errors.
TE combines lower temperature error with approximately calibrated predictive distributions under a more demanding spatial evaluation.

The Geysers geothermal field in California provides a demanding demonstration of this capability.
Its thermal structure includes a vapor-dominated reservoir near $240\,^\circ$C and a deeper, less permeable reservoir in the northwest where temperatures reach approximately $400\,^\circ$C \citep{Garcia_Geothermics_2016, Guo_JGRSE_2022}.
The upper boundary of the hotter reservoir varies laterally, placing different thermal regimes at comparable depths \citep{Guo_JGRSE_2022}.
The measurements around The Geysers reflect substantial thermal heterogeneity (Fig.~\ref{fig:geothermal}d,e).
Near 2~km depth, some observations are in the $50$--$100\,^\circ$C range while others are in the much hotter $200$--$250\,^\circ$C range. 
Capturing this requires predictions that represent localized thermal anomalies alongside the surrounding regional temperature field.

TE resolves this complex temperature distribution with 95.4\% coverage of its nominal 95\% prediction intervals, compared with 74.0\% for In-Context Earth (Fig.~\ref{fig:geothermal}d,e). 
The TE intervals include one hot observation near 2~km and two deeper hot observations that are outside In-Context Earth intervals. 
The improvement addresses a consequential limitation of the earlier model, which captured the broad thermal trend but underpredicted localized heat anomalies \citep{Omalley_ArXiv_2026}.
TE predictive distributions accommodate these anomalies while maintaining coverage of cooler observations at similar depths.
This brings the uncertainty estimates into agreement with observed thermal variability at a complex geothermal site where regional trends alone provide an incomplete description.
We explore the uncertainty quantification in the context of this geothermal example. 
Fig.~\ref{fig:geothermal} shows the uncertainty quantification is well-calibrated on the test set with a Kolmogorov-Smirnov (KS) statistic of 0.047. 
TE performs well on the majority of modalities and the KS statistic for temperature is slightly lower than the median KS statistic for the other continuous modalities in the calibration figure (median KS is 0.050 -- see Supplementary Information for more details) 

\subsection*{Multimodal context for geophysical interpretation} 
Crustal stress orientation provides an interpretable geophysical test if TE can condition predictions on in-context measurements and incorporate measurement metadata.   
The World Stress Map (WSM) compiles azimuths of maximum horizontal compressive stress, $S_{\mathrm{Hmax}}$, inferred from multiple observation types \citep{Rajabi_WSM_2025}.
Stress orientation estimates are derived using earthquake source geometry and borehole breakouts from in situ well-log observations.
Stress tensor inversion methods using multiple focal mechanism are applied when measurements are closely located. 
Single focal mechanism estimates are obtained following protocols established to directly interpret the source geometry using the report focal planes. 
For single-focal-mechanism records, the WSM derives SHmax directly from the reported P-axis, so the prediction is nearly present in context.
A model that has learned to select relevant modality information should recover it and failure to do so  would indicate a flawed design.
The test here is not whether TE can predict stress orientation correctly, but whether it can find the one relevant observation among context drawn from 210 modalities without \textit{apriori} conditioning and change what is used from info in the metadata. 

\begin{figure}[tbp]
    \centering
    \includegraphics[width=\columnwidth]{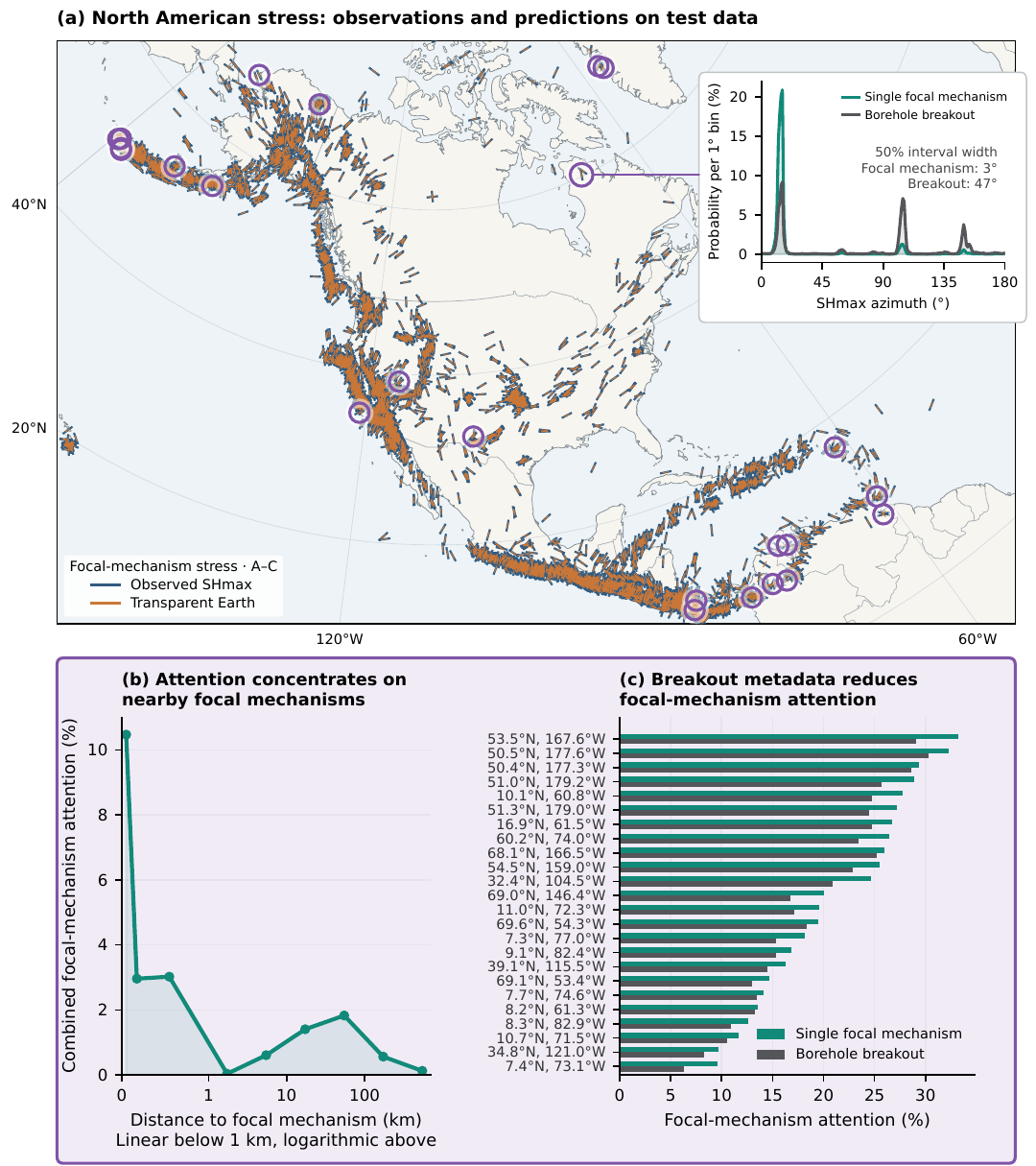}
    \caption{Stress prediction and the role of measurement metadata. (a) Observed and predicted maximum horizontal stress orientations for 9,325 quality A--C focal-mechanism-derived WSM records in the North American test region. The inset compares predictive distributions for one location when the query measurement type is changed from single focal mechanism to borehole breakout. (b) Combined attention to P-axis, T-axis, and strike observations as a function of three-dimensional distance, averaged over 24 single-focal-mechanism queries. (c) Paired focal-mechanism attention shares at the same locations before and after changing the measurement-type metadata. Attention is averaged across transformer layers and heads and normalized over context observations. North American WSM stress values are withheld. Other modalities remain available.} 
    \label{fig:stress}
\end{figure}

For this example the WSM $S_{\mathrm{Hmax}}$ values for North America ($7$--$84^\circ$N and $180$--$50^\circ$W) are predicted.
No North American $S_{\mathrm{Hmax}}$ labels are used during training or provided as prediction context.
Only $S_{\mathrm{Hmax}}$ observations outside the region and non-target contextual modalities are available.
The query metadata specify the measurement type, quality, and reported faulting regime.
$S_{\mathrm{Hmax}}$ predictions are made for the highest quality WSM values (A, B, and C quality in the WSM nomenclature) that include 9,325 focal-mechanism-derived azimuths in North America (Figure \ref{fig:stress}a). 
TE passes this test with a MAE of 6.3$^\circ$ and a median of 1.4$^\circ$, indicating TE recovers the WSM derivation for stress orientation from context. 

For queries identified as single focal mechanisms, the transformer assigns strong attention to the nearest focal mechanisms (Fig.~\ref{fig:stress}b), which can be the same focal mechanism used by the WSM for that data point.
This is the information a subject matter expert would use to interpret a single-focal-mechanism stress observation, and TE learns to emphasize it without access to regional WSM stress values.
Changing only the query measurement type in the textual metadata to borehole breakout reduces focal-mechanism attention at all 24 examined locations, with a median decrease of 2.0\% (Fig.~\ref{fig:stress}c). 
The context observations, query coordinates, quality, and remaining metadata are held fixed in this comparison.
Predictive distributions also generally broaden, reflecting the fact that the shallower borehole stress data is generally harder to predict than the deeper data derived from focal mechanisms.
The shortest interval containing 95\% of predicted probability widens at 15 of the 24 locations, stayed approximately the same at 2 locations, and decreased at 7 locations, with a median increase of $5^\circ$. 
The text representation allows TE to adjust which observations it uses according to how the target quantity was measured.
More broadly, the use of text provides a way for TE and future versions to naturally incorporate complex metadata, which is important in subsurface measurements that often contain nuances that are difficult to systematize and quantify.
The model reproduces the expected distinction between stress inferred from a single source mechanism and stress inferred from a borehole observation.

\section*{Discussion}
TE incorporates 210 geoscience modalities into a shared model that matches or exceeds published benchmark scores across bathymetry, lithology, and geothermal applications.
Multimodal context improves the GEBCO, FORCE lithology, and bottom-hole-temperature results relative to architecture-matched target-only models (Table~1).
Text representations of measurements, metadata, and class descriptions provide a common language for these diverse observations, while local contextual information enables strong performance with a small model.
The resulting predictions show more than gains in accuracy.
TE selects nearby focal mechanisms when predicting stress derived from those mechanisms, uses complementary gravity products to resolve seafloor structure, produces lithology predictions that can be interpreted alongside original well descriptions, and makes predictions with calibrated uncertainty including at complex geothermal sites.
These results demonstrate that a compact model can learn useful relationships across disciplines by interpreting observations supplied in-context.
This establishes a practical foundation for making data collected for one subsurface question useful in answering many others.

General-purpose large language models answer detailed factual questions without being provided relevant information, placing substantial demands on both recall and interpretation from the memorized material during model training.
By design the query-centered spatial representation restricts the opportunity to memorize properties at specific geographic locations.
Providing nearby observations as context means TE does not need to memorize information about the subsurface in its parameters, allowing model capacity to be directed toward interpreting measurements and learning in-context relationships.
The global-context ablation supports this interpretation, as nearby observations improved predictions for 205 of 210 modalities.
This division of information provides an explanation for how a model with seven million trainable parameters can achieve strong performance across diverse Earth properties. 

A central benefit of foundation models is the consolidation of specialized prediction systems into a common reusable model.
TE demonstrates this benefit for subsurface geoscience -- one global model matches or exceeds published benchmark scores across distinct tasks and regions.
The single-target models with access to the same multimodal context achieve comparable accuracy, demonstrating that these capabilities can be consolidated without sacrificing predictive performance on the tested targets.
A single model is also far cheaper to train than a collection of task-specific models.
Training TE to predict all 210 modalities used an estimated 419 GPU-hours. 
Repeating this with the same architecture and the same 210 context modalities to predict just one target used an estimated 12 to 300 GPU-hours for the four main targets tested, with a median of about 46 hours. 
All 210 targets with separate models would cost roughly 23 times as much as training TE. 
These single-target models achieved accuracy comparable to TE on their targets, indicating the shared model provides a computational cost reduction without a loss in performance.

An outstanding goal is to achieve better positive transfer between tasks.
The stress and bathymetry results show how this broad collection becomes useful through the selection of locally relevant information (Figs.~\ref{fig:stress} and \ref{fig:bathymetry}).
The dependence of attention on stress measurement metadata is particularly informative because it follows an established distinction between values derived from a single focal mechanism and inferred from a borehole breakout.
The model can use the meaning of an observation, in addition to its value and location, to determine its relevance.

The application studies show why benchmark accuracy and geological interpretation must be considered together.
Preservation of seafloor structure, agreement with original well descriptions, and representation of local thermal variability reveal properties of the predictions that aggregate scores alone do not capture (Figs.~\ref{fig:bathymetry}, \ref{fig:lithology}, and \ref{fig:geothermal}).
In particular, the lithology examples demonstrate that reference labels are interpretations that simplify heterogeneous rocks and contain errors.
Disagreement can therefore motivate examination of the underlying observations, rather than being treated automatically as a failure of the model.
The temperature calibration results address a complementary requirement that predictive probabilities reflect the errors in the model predictions.
These findings support evaluating subsurface models through both quantitative benchmarks and the geological evidence needed to interpret their predictions.

The reliability of TE predictions depends on the distribution and relevance of the available observations.
The accurate recovery of single-focal-mechanism stress depends on nearby mechanisms that directly encode the target, and with this in-context design similar accuracy should not be expected where observations are lacking.
Other datasets highlight similar limitations.
Much of the temperature training and evaluation data is from oil and gas wells, whose locations and depths reflect exploration and development priorities rather than a uniform sampling of the subsurface.
The reported errors therefore characterize performance on that sampled population.
Spatial holdouts test transfer to excluded geographic regions, but do not remove the bias toward drilled settings or establish equivalent performance in all geological environments.
These differences in coverage remain important when interpreting the global predictions.

The ability to represent additional modalities and class vocabularies through text provides a practical route to broadening the coverage of subsurface properties without expanding the trainable architecture.
Few-shot adaptation and zero-shot prediction for new modalities are long-term goals that TE does not achieve.
Our results provide a basis for pursuing those goals through a shared representation of measurements and their metadata.
More broadly, they demonstrate the value of making existing geoscience observations usable across disciplinary boundaries, allowing data collected for one purpose to inform a wider range of subsurface questions.


\newpage
\section*{Methods}\label{sec:methods}

\subsection*{Global to Local Earth Observation Datasets}
\subsubsection*{Modality Quality Control and Preprocessing}

We integrate 210 modalities into a common representation of georeferenced observations. 
These include geophysical measurements, geochemical analyses, geological classifications, borehole measurements, and geodetic observations.
Each modality specifies a measurement with the latitude, longitude, and depth.
The modality catalog describes the property, units, source, and measurement semantics, while a separate metadata catalog specifies the observation attributes available to the model.
Multiple properties from the same source are represented as separate modalities.

Preprocessing is specific to each source dataset.
The common data loader removes observations with missing required fields and invalid latitude and longitude coordinates.
Where explicitly configured, missing depths are assigned a fixed value of zero for a surface measurement.
Observations missing one modality do not require discarding all observations from other modalities at that location.
Source-specific preparation includes harmonizing units and class names and, for the external benchmark datasets, removing specified target observations and duplicate records from the development data.

Continuous measurements are represented in their configured physical or transformed units.
For example, geothermal gradient and heat flux use base-10 logarithms, whereas borehole temperature and workshop bathymetry use their original units.
Nonperiodic continuous modalities use 128 bins with edges fitted to training-data quantiles, retaining a fixed number of bins even when some quantiles coincide.
Periodic modalities use 180 equally spaced bins over their specified period.
Maximum horizontal stress orientation has a period of $180^\circ$, while the focal-mechanism and moment-tensor azimuth modalities use $360^\circ$.
Categorical modalities retain their own class vocabularies via textual descriptions of the classes.

\subsubsection*{Spatial Indexing, Context Selection, and Context Retrieval}

The spatial distribution of observations varies dramatically across modalities, from individual field measurements to global raster products.
For each prediction query, the model retrieves context separately for each eligible modality using KD-tree indexes in three-dimensional Earth-centered Cartesian coordinates \citep{Bentley_CACM_1975}.
The coordinates include depth through the radial distance from the Earth's surface.
Node-local spatial-index services allow multiple training processes to share these indexes.

The model learns from varying amounts of within-modality and complementary information.
The context budget balances computational efficiency with information from multiple modalities.
During training, the number of target-modality context observations is sampled uniformly from 0 to 64, and the number for each other modality is sampled independently from 0 to 16.
The target modality is additionally omitted from context with probability 0.45.
Thus, the total context length varies with the sampled counts and available modalities.

Distance-based sampling combines local and global observations.
For each included modality, globally random context is selected with probability 0.1.
Otherwise, a local candidate pool is retrieved with a size multiplier sampled from $\{2,4,8,16,32\}$ relative to the number of observations that will be provided in context.
For the target modality, the nearest, random, and farthest subsets of this local pool are selected with equal probability.
For other modalities, the nearest subset is selected with probability 0.9 and a random subset with probability 0.1.
Here, farthest refers to the most distant data points in the local candidate pool, rather than globally distant observations.
The query record itself is excluded from its target-modality context.

We use a spherical logarithmic map centered on each query location to promote learning of transferable spatial patterns.
For a context observation at latitude and longitude $(\phi,\lambda)$ and a query at $(\phi_q,\lambda_q)$, define
\begin{equation}
\begin{aligned}
e &= \cos\phi\sin(\lambda-\lambda_q)\\
n &= \cos\phi_q\sin\phi-\sin\phi_q\cos\phi\cos(\lambda-\lambda_q)\\
c &= \sin\phi_q\sin\phi+\cos\phi_q\cos\phi\cos(\lambda-\lambda_q)\\
s &= \sqrt{e^2+n^2}\\
d &= \operatorname{atan2}(s,c)\\
x &= ed/s\\
y &= nd/s
\end{aligned}
\end{equation}
When the query and context points share the same latitude and longitude, the context location maps to the tangent-plane origin.
Depth is standardized using each modality training-data mean and standard deviation, and clipped to $[-8,8]$.
The mean standardized depth of the valid context observations is then subtracted from both context and query depths.

Random rotations of the horizontal tangent-plane coordinates augment the training instances.
These rotations are applied only during training and leave measured values and metadata unchanged.
During inference, the tangent-plane axes retain their east and north orientation.
The query token also receives a learned linear projection of the sine and cosine of its absolute latitude.
The model therefore retains latitude-dependent information while representing horizontal relationships relative to the query, without directly supplying absolute longitude.

\subsection*{TE Model}
\subsubsection*{Model Design}

The TE architecture integrates text-conditioned measurement representations, geometry-aware positional encodings, transformer self-attention over irregularly distributed observations, and shared decoders for continuous, periodic, and categorical outputs.
The model has approximately seven million trainable parameters. 
The pretrained text encoder is frozen and used offline to construct cached embeddings.

\subsubsection*{Input Representation and Embedding}

Each context observation is represented as a composite token encoding spatial location, measurement modality, metadata, and observed value.
Following geometric normalization, sinusoidal positional encoding with 16 frequency scales is applied to the two horizontal coordinates.
For each coordinate $u$, the encoding contains $\sin(2^k\pi u)$ and $\cos(2^k\pi u)$ for $k=0,\ldots,15$.
The standardized, centered depth enters as a scalar rather than through this sinusoidal encoding.

The modality component projects frozen text embeddings from measurement descriptions into the 256 hidden dimension representation.
The embeddings are generated using the text encoder of EmbeddingGemma 2 with no task prefix \citep{embeddinggemma2_2026}.
For observations with categorical metadata, the description combines the modality text with the recorded metadata before text encoding.
This combined embedding replaces the static modality description for that observation.
Observations without such metadata use the static description as a fallback.
The same learned linear projection is shared across modality and metadata descriptions.

Numeric metadata are incorporated through text embeddings describing the corresponding fields, weighted by standardized numeric values and learned terms distinguishing present and missing values.
Numeric values are centered on their training-data median, scaled by the interquartile range, and clipped to $[-8,8]$.
When the interquartile range is zero, we use the training-data standard deviation as a fallback.
Recorded metadata are supplied for both context observations and prediction queries during training.
During evaluations, static modality descriptions are used, except in the stress analyses where the metadata are included.
For stress, these include indicator type, quality class, stress regime, measurement method, crustal flag, and reported azimuth uncertainty \citep{Rajabi_WSM_2025}.

The value component encodes continuous observations using two-hot interpolation between adjacent bin centers.
For a value $v$ between distinct adjacent centers $c_j$ and $c_{j+1}$, the context value embedding is
\begin{equation}
\mathbf{v}(v)=(1-\alpha)\mathbf{e}_j+\alpha\mathbf{e}_{j+1},
\qquad \alpha=\frac{v-c_j}{c_{j+1}-c_j}.
\end{equation}
Values beyond the nonperiodic center range are assigned to the nearest endpoint.
Periodic interpolation wraps between the final and first bins.
The value embeddings are shared across nonperiodic continuous modalities, with a separate shared embedding table for periodic values.
Categorical context values use a learned projection of the frozen text embedding describing the observed class, normalized to unit length.

Spatial features, text conditioning, numeric metadata, and value embeddings are combined additively in the hidden representation.
The query token uses the same spatial and text representations but has no observed-value contribution.
A learned query marker distinguishes it from context observations.
This representation allows measurements with different units, metadata, and class vocabularies to enter a common transformer.

\subsubsection*{Transformer Encoder Architecture}

The embedded context observations and query form a sequence processed by a Transformer encoder \citep{Vaswani_NeurIPS_2017} with eight layers, eight attention heads, hidden dimension 256, and feed-forward dimension 1024.
Layer normalization precedes each attention and feed-forward sublayer, and residual connections add their outputs to the input representation.
The feed-forward sublayers use ReLU activations.
Dropout is set to zero.
Padding masks exclude unused context slots from attention.

Layers are initialized independently.
The attention output and second feed-forward projections are scaled at initialization by $1/\sqrt{2L}$, where $L=8$ is the number of encoder layers, and their biases are initialized to zero.
All context tokens and the query participate in self-attention, allowing the model to combine relationships among observations before producing the final query representation.

\subsubsection*{Shared Output Heads}

The final hidden state of the query token is passed to a decoder appropriate to the target value type.
All nonperiodic continuous modalities share one layer-normalized linear head producing 128 logits.
Periodic modalities share a separate head producing 180 logits.
A softmax converts these logits into probabilities over the target modality bins.

Categorical outputs use a shared candidate-scoring decoder.
The query state undergoes layer normalization and a learned linear projection.
Each candidate class description is encoded by the frozen text encoder and mapped through a shared learned projection, then normalized to unit length.
Dot products between the projected query and the normalized candidates give class logits, with a softmax over the target modality vocabulary.
The class with the largest probability is the predicted label.
Separate shared projections are used for categorical context values and output candidates.
This design accommodates different numbers of classes without a separate trainable classification head for each modality.

Continuous point predictions use the probability-weighted mean of bin centers.
For logarithmically transformed targets, benchmark predictions invert the transformation after taking this expectation in the model target space, e.g., resulting effectively in a geometric mean for a log-transformed variable.
Periodic predictions use a circular mean with the appropriate period, including the axial $180^\circ$ periodicity of maximum horizontal stress.

\subsection*{Training and Validation}
\subsubsection*{Training Data Construction}

Training data consist of query-context-target triplets sampled from the integrated multimodal dataset.
The default partition assigns entire $1^\circ\times1^\circ$ latitude--longitude blocks to training, validation, and test sets with probabilities 0.90, 0.05, and 0.05 using a deterministic hash and split seed 1.
These are block-assignment probabilities rather than exact fractions of observations.
Source-specific benchmark holdouts are prepared separately and take precedence over this default protocol.
The North American stress test region spans $7$--$84^\circ$N and $180$--$50^\circ$W, with all stress records inside that rectangle assigned to the test set.
FORCE competition test-well labels are absent from the lithology development table, and GeoLink lithology is excluded from TE since it overlaps with FORCE in some locations, causing contamination.
For geothermal gradient, we reserve 20\% of the Colombian benchmark observations for testing using a fixed random split.
We combine the remaining 80\% with the other available gradient sources and use the combined dataset entirely for training.

Training queries and their context observations come from the training partition.
Each epoch consists of one million sampled queries, with rows sampled with replacement within the selected modality.
An epoch therefore represents a fixed training budget rather than one pass through every dataset.
Variable-length context sequences are padded for batching, and their unused slots are masked.

\subsubsection*{Loss Function and Optimization}

The training objective is cross-entropy between predicted probabilities and target encodings,
\begin{equation}
\mathcal{L}=-\frac{1}{B}\sum_{i=1}^{B}\sum_{j=1}^{V_{m_i}}y_{ij}\log p_{ij},
\end{equation}
where $B$ is the batch size, $m_i$ is the query modality, and $V_{m_i}$ is its number of bins or classes.
Continuous and periodic targets use the same two-hot interpolation as their context values, while categorical targets use one-hot class labels.
There are no task-specific coefficients that weight different tasks differently for this loss function.

The balance between tasks is controlled through query sampling.
If modality $m$ contains $n_m$ training observations, its query probability at epoch $t$ is
\begin{equation}
q_m(t)=\frac{n_m^{0.375}a_m(t)}{\sum_{r}n_r^{0.375}a_r(t)},
\end{equation}
where the sum includes modalities eligible for training queries.
The static exponent gives larger datasets greater weight without sampling in direct proportion to their size.
The adaptive multiplier $a_m$ begins at one.
After 20 validation evaluations without improvement in that modality's objective loss, it is halved, down to a minimum of 0.125, and the patience counter resets.
The probabilities are renormalized after these changes.
The adaptive procedure changes query frequency rather than multiplying the per-example loss.
Adaptive query sampling helped during model development with approximately 20 modalities, but at the scale of 210 modalities, the combined dataset-size weighting and adaptive query sampling procedure had little effect on median CRPS compared with uniform target sampling.
This operates at the data-sampling stage, whereas GradNorm adjusts task loss weights using gradient magnitudes \citep{Chen_ICML_2018} and PCGrad modifies conflicting task gradients \citep{Yu_NeurIPS_2020}.

We employ the AdamW optimizer \citep{Loshchilov_ArXiv_2017} with peak learning rate $2\times10^{-4}$, weight decay 0.01, and gradient clipping at norm 10.
The learning rate increases linearly from $10^{-5}$ over the first 1,000 optimizer steps.
After warmup, it is halved when the aggregate validation objective plateaus under a patience setting of six evaluations, with a minimum learning rate of $1.25\times10^{-5}$.
The global batch size is 256 across two nodes, each with eight GPUs, using distributed data parallelism and bfloat16 mixed precision. 
Training starts from random initialization, with a maximum of 1,000 epochs and early stopping after 20 epochs without improvement in the aggregate checkpoint-selection score.

\subsubsection*{Validation Metrics and Checkpoint Selection}

Validation during training uses 100,000 queries sampled across modalities and the full-context policy.
Context contains training and validation observations, excluding the query record itself, with 64 target-modality observations and 16 observations per other eligible modality.
Training-time context dropout and random context selection are disabled.
The checkpoint-selection score is the mean of the per-modality validation objective losses over modalities with evaluated queries.
One checkpoint is selected for the entire model, rather than choosing a separate epoch for each modality.
This validation protocol is distinct from the final target-holdout evaluation described below.

For the global-context ablation, we trained a second model with the same data, architecture, and target-sampling procedure as TE.
During training, TE selects globally random context with probability 0.1 for each included modality.
The ablation model selects globally random context for every included modality during both training and evaluation.
Both models use the same number of context observations and are evaluated on the same held-out queries (Fig. S2).
The single-modality baselines are separately trained models with one target modality and only that modality in context.
They retain the transformer dimensions and the target modality value representation.
These are the single-modality comparisons in Figs.~\ref{fig:bathymetry}, \ref{fig:lithology}, and \ref{fig:geothermal}.

\subsection*{Model Inference Tests}
\subsubsection*{Benchmark Evaluation and Geographic Holdouts}

Except for the global-context ablation, evaluations use 32 nearest target-modality context observations from the training and validation partitions and eight nearest observations from each other eligible modality. 
For these other modalities, observations from the training, validation, and test partitions remain available.
Thus, test target values are withheld without discarding complementary measurements at test locations.
Configured exclusions still apply, including exclusion of elevation when predicting workshop bathymetry.

The bathymetry evaluation in Fig.~\ref{fig:bathymetry} uses the full GEBCO test locations satisfying the workshop 4~km minimum separation from training observations, together with all 9,292 seamount-summit and 1,112 deep-location queries \citep{Sandwell_JGRSE_2026}. 
Seamounts and deeps are reported as validation data for consistency with \citet{Sandwell_JGRSE_2026} but they were not included in the validation dataset for TE.
Instead the bathymetry validation data was split from the \citet{Sandwell_JGRSE_2026} training data using the  $1^\circ \times 1^\circ$ geographic blocks as was done for most modalities.
The GEBCO test provides the comparison away from direct training soundings.

The lithology evaluation in Fig.~\ref{fig:lithology} over 1 million observations with five-fold cross validation for consistency with existing evaluations \citep{Dischington_FORCE_2020}. 
The four measured well-log modalities are gamma ray, bulk density, neutron porosity, and compressional-wave transit time.
These logs remain available at test wells, while their lithology labels do not enter context.
We report accuracy pooled across all out-of-fold predictions.

The borehole-temperature benchmark in Fig.~\ref{fig:geothermal} uses 30,241 observations in US test blocks. 
Geothermal-gradient and vertical-heat-flux errors are computed in physical units. For African heat flow, we withheld the original test partition from training. Before scoring, we excluded 60 likely cross-catalog duplicates: a measurement was excluded if a record in the heat-flow train/validation pool lay within 10 horizontal meters and its heat-flow value differed by at most 0.005\,mW/m$^2$, regardless of recorded depth. Both models were scored on the remaining 122 measurements over the full observed range. 
Published temperature reference scores retain their original splits \citep{Aljubran_GE_2024,Nakata_ArXiv_2026,Omalley_ArXiv_2026}.

We report mean absolute error for temperature and geothermal gradient, root mean squared error for vertical heat flux, and the 60th percentile of absolute depth error for bathymetry.
Lithology accuracy is the fraction of data points whose highest-probability class matches the reference label.
Top-3 accuracy counts a match among the three highest-probability classes.
Per-well accuracies are computed over the sampled observations in each well.
Stress errors use the shortest angular separation modulo $180^\circ$.
The stress map in Fig.~\ref{fig:stress} includes quality A--C records derived from single focal mechanisms, formal inversions of multiple mechanisms, and averages of multiple mechanisms.
Indicator-specific comparisons distinguish these focal-mechanism records from borehole-breakout records.
The map error is summarized by the median absolute angular error, while the single-modality comparison uses the mean absolute angular error. 

\subsubsection*{Uncertainty Quantification and Calibration}

The probabilistic bin outputs provide predictive distributions as well as point estimates.
We assess calibration by comparing predictive probabilities with observed frequencies \citep{Gneiting_JRSSB_2007}.
For continuous nonperiodic modalities, we construct a continuous cumulative distribution by assigning uniform probability density within each fitted bin.
We use the resulting cumulative distribution to compute predictive intervals and assess calibration.
Central 95\% prediction intervals are obtained from its 0.025 and 0.975 quantiles.
For each held-out observation $y_i$, the probability integral transform is $u_i=F_i(y_i)$, where $F_i$ is the predicted cumulative distribution.
Calibration is summarized by the Kolmogorov--Smirnov statistic
\begin{equation}
D=\sup_{0\leq u\leq1}|\widehat{F}_U(u)-u|,
\end{equation}
where $\widehat{F}_U$ is the empirical cumulative distribution of the PIT values.
Both sides of each empirical jump are included when computing the maximum gap.
The calibration panel in Fig.~\ref{fig:geothermal} uses the full US temperature test sample.

The Geysers panels in Fig.~\ref{fig:geothermal} compare observed temperatures at their individual locations and depths with the central prediction intervals from TE and In-Context Earth \citep{Omalley_ArXiv_2026}.
Each query and any temperature records with exactly matching coordinates and depth are removed from TE temperature context.
The continental maps in Fig.~\ref{fig:geothermal} show predictive mean temperature at 3~km depth on a land-masked grid with $0.15^\circ$ spacing.

We report the shortest contiguous arc containing at least 50\% of the predicted probability for the example in Fig.~\ref{fig:stress}a and at least 95\% for the comparison across all 24 locations.
We search over all starting bins on the $180^\circ$ circle, accumulating probability through consecutive bins and allowing the arc to cross the $0^\circ/180^\circ$ boundary.
The minimum arc width is reported in degrees at the model's $1^\circ$ bin resolution.
This circular interval differs from the central intervals used for temperature.

\subsubsection*{Attention Pattern Analysis and Model Interpretability}

Attention analyses use the query-to-context attention weights from every transformer layer and head.
Weights are normalized over valid context observations, excluding the query self-attention, and averaged across layers and heads.
Modality attention share is the sum over its context tokens.
For the regional bathymetry ranking in Fig.~\ref{fig:bathymetry}, this share is divided by the number of context observations from that modality and then averaged over regional queries.
This per-token ranking avoids giving a modality a higher rank solely because it has more context slots.

The bathymetry ablation in Fig.~\ref{fig:bathymetry} uses one fixed ranking from the full-context regional predictions.
All observations from the highest-ranked modalities are cumulatively masked without replacement or retraining, and the same GEBCO queries are evaluated after each removal.
Regional maps show the full-context predictions, ablated predictions, and their differences on a common grid.
The ablations measure sensitivity to the removed information in addition to describing its attention allocation.

The stress metadata study in Fig.~\ref{fig:stress} uses 24 quality-C single-focal-mechanism records from the North American test region. 
Eligible records have a cached description for the modified borehole-breakout metadata.
Locations are selected by a diversity-based farthest-point procedure using latitude, longitude, depth, distance to the nearest focal mechanism, nearby P-axis angular dispersion, and stress regime.
For each selected observation, only the query indicator type is changed from single focal mechanism to borehole breakout.
Coordinates, depth, other metadata, and the context observations remain fixed within each pair.
These are metadata counterfactuals rather than paired observations from two measurement methods.
The distance analysis sums attention across P-axis, T-axis, and strike context observations within distance bins for each query and then averages over the 24 queries, retaining zero contributions from empty bins. 
Distances are three-dimensional separations in Earth-centered coordinates.

\subsection*{Use of generative AI}
ChatGPT and Claude were used to help prepare the manuscript, develop the code, and make the workflow reproducible.






\bmhead{Acknowledgements}
This material is based upon work supported by the U.S. Department of Energy, Office of Science, Office of Basic Energy Sciences, Geosciences program under Award Numbers LANLECA1 (support for DO and BS) and LANLE3CB (support for CWJ and PL). SM, PL, BS, EL, ND, HV, and DO were supported by Los Alamos National Laboratory's Laboratory Directed Research \& Development program through the Artimis project.

\bmhead{Data and code availability}
The \href{https://github.com/lanl/transparent-earth}{code}
is available on GitHub. The
\href{https://huggingface.co/datasets/omalled/transparent-earth-data}{dataset}
and \href{https://huggingface.co/omalled/transparent-earth-weights}{trained model weights}
are available on Hugging Face.

\bibliography{sn-bibliography}

\end{document}


\title[Article Title]{Supplementary Information for ``Transparent Earth: A Foundation Model that Speaks Darwin's Subsurface Dialects"}

\author[1]{\fnm{Christopher W.} \sur{Johnson}}
\author[1]{\fnm{Sandro} \sur{Malusà}}
\author[1]{\fnm{Pablo} \sur{Lara}}
\author[1]{\fnm{Bharat} \sur{Srikishan}}
\author[1]{\fnm{David} \sur{Coblentz}}
\author[1]{\fnm{Earl} \sur{Lawrence}}
\author[1]{\fnm{Nathan A.} \sur{DeBardeleben}}
\author[1]{\fnm{Hari} \sur{Viswanathan}}
\author*[1]{\fnm{Daniel} \sur{O'Malley}}\email{omalled@lanl.gov}

\affil[1]{\orgname{Los Alamos National Laboratory},
\orgaddress{\city{Los Alamos}, \state{New Mexico},
\postcode{87545}, \country{USA}}}

\maketitle

This Supplementary Information includes Figures S1-S2 and Tables S1-S6.

\begin{figure}[h]%
\makeatletter
\renewcommand{\fnum@figure}{Supplementary Fig. \thefigure}
\makeatother
\renewcommand{\thefigure}{S\arabic{figure}}
\centering
\includegraphics[width = 10cm]{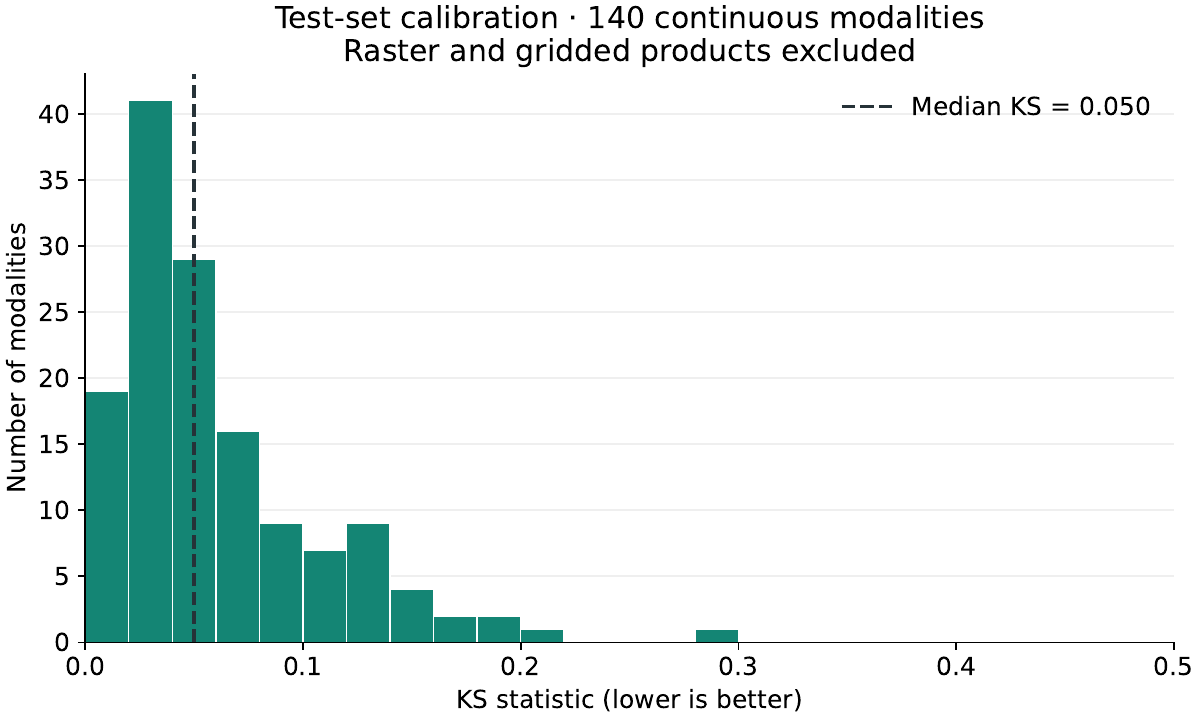}
\caption{The distribution of the Kolmogorov-Smirnov (KS) statistic for continuous, nonperiodic modalities on test data is shown. The distribution is clustered near 0, indicating well-calibrated uncertainty quantification. The median KS statistic is 0.050, only 26 of 140 continuous, nonperiodic modalities have a KS exceeding 0.1, and only 2 of 140 have a KS exceeding 0.2}
\end{figure}

\begin{figure}[h]%
\makeatletter
\renewcommand{\fnum@figure}{Supplementary Fig. \thefigure}
\makeatother
\renewcommand{\thefigure}{S\arabic{figure}}
\centering
\includegraphics[width = 10cm]{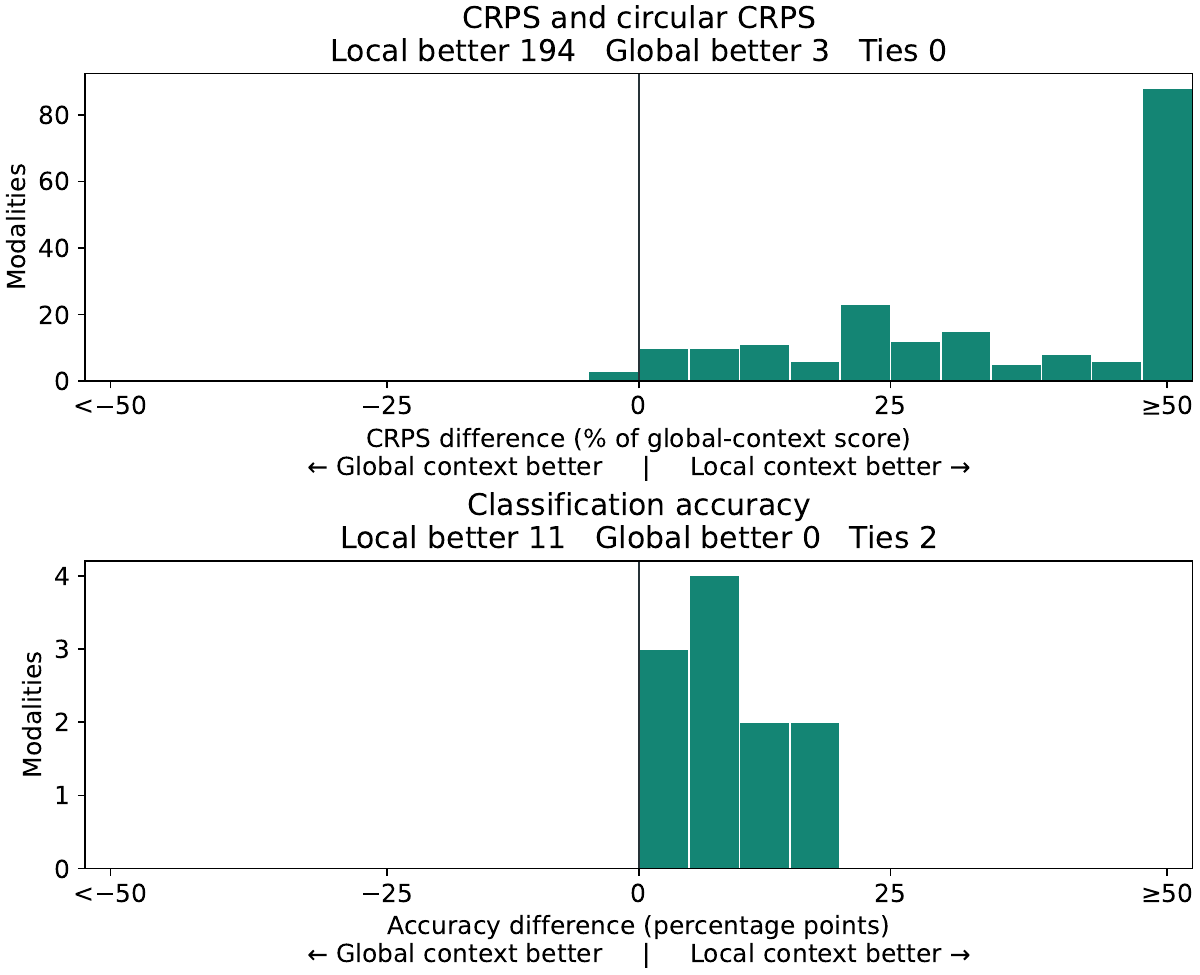}
\caption{Effect of local context on predictive performance. TE and the global-context model were evaluated on the same held-out observations, with up to 10,000 observations per modality. The upper panel shows the percentage reduction in CRPS or circular CRPS with local context relative to global context. The lower panel shows the difference in classification accuracy in percentage points. Positive values favor local context in both panels. Two classification tasks had equal accuracy and are omitted from the bars.}
\end{figure}

\begingroup\footnotesize\setlength{\tabcolsep}{3pt}
\begin{longtable}{@{}>{\raggedright\arraybackslash}p{.24\linewidth}r>{\raggedright\arraybackslash}p{.20\linewidth}>{\raggedright\arraybackslash}p{.18\linewidth}>{\raggedright\arraybackslash}p{.17\linewidth}@{}}
\caption{Data used by TE. Counts give usable records in the configured source tables across splits. Counts exclude target records held in separate benchmark test files. Counts are per modality. For example, one earthquake can supply both a P-axis azimuth and a T-axis azimuth. Coverage gives latitude and longitude bounds rounded to the nearest degree.}\label{tab:data-inventory}\\
\toprule Modality & Records & Coverage & Units & Data type \\ \midrule\endfirsthead
\toprule Modality & Records & Coverage & Units & Data type \\ \midrule\endhead
\bottomrule\endfoot
\addlinespace\multicolumn{5}{@{}p{.97\linewidth}@{}}{\textbf{Regional bottom-hole temperatures}}\\*
\multicolumn{5}{@{}p{.97\linewidth}@{}}{We combine the US bottom-hole observations compiled by Aljubran and Horne, the UK Onshore Geophysical Library temperature records, the Alberta Geological Survey data and Geoscience Australia’s OzTemp compilation. \href{https://doi.org/10.15121/2324793}{US compilation}. \href{https://ukogl.org.uk/blog/archives/}{UK archive}. \href{https://ags.aer.ca/publications/all-publications/dig-2021-0029}{Alberta DIG 2021-0029}. \href{https://pid.geoscience.gov.au/dataset/ga/70604}{OzTemp}.}\\*
Bottom-hole temperature & 648,002 & 43$^\circ$S--60$^\circ$N\newline 124$^\circ$W--154$^\circ$E & $^\circ$C & Borehole measurement \\
\addlinespace\multicolumn{5}{@{}p{.97\linewidth}@{}}{\textbf{Geothermal gradient compilations}}\\*
\multicolumn{5}{@{}p{.97\linewidth}@{}}{We combine the Colombian benchmark training partition with the Kolawole and Evenick compilation. Its sources include SMU, Hasterok, Jessop et al., Geoscience Australia, BOEM and Tanaka et al. We take the base-10 logarithm of positive gradients. \href{https://www.sciencedirect.com/science/article/pii/S1674987123001524}{Global compilation}. \href{https://doi.org/10.1016/j.geothermics.2024.103074}{Colombian benchmark}.}\\*
Geothermal gradient & 159,635 & 88$^\circ$S--90$^\circ$N\newline 180$^\circ$W--180$^\circ$E & $\log_{10}(^\circ\mathrm{C}/\mathrm{km})$ & Gradient estimate \\
\addlinespace\multicolumn{5}{@{}p{.97\linewidth}@{}}{\textbf{Global Heat Flow Database and African heat-flow benchmark}}\\*
\multicolumn{5}{@{}p{.97\linewidth}@{}}{The 2024 Global Heat Flow Database supplies heat flow and thermal conductivity. The heat-flow target combines 71,706 usable records from this compilation with 1,588 from the African NGHF benchmark training partition. We use the base-10 logarithm of positive heat flow. \href{https://doi.org/10.5880/fidgeo.2024.014}{GHFDB 2024}.}\\
\end{longtable}\endgroup

\begingroup
\small
\setlength{\tabcolsep}{4pt}
\renewcommand{\arraystretch}{1.15}
\begin{longtable}{@{}>{\raggedright\arraybackslash}p{0.36\linewidth}>{\raggedright\arraybackslash}p{0.16\linewidth}>{\raggedright\arraybackslash}p{0.19\linewidth}rr@{}}
\caption{Transparent Earth test performance across all modalities. We score the full eligible test cohort for each modality. Accuracy is reported in percent with higher values indicating better performance. CRPS and circular CRPS have the indicated target units, with lower values indicating better performance. The context contains 32 target-modality observations from training and validation and eight observations per other eligible modality, including observations from its test partition. Target test values are withheld. CRPS uses uniform density within each bin and point masses for zero-width bins. Log-transformed targets are scored on their logarithmic scale. Circular CRPS uses the configured angular period. FORCE accuracy pools five-fold out-of-fold predictions across 113 wells, with each well excluded from its predicting model's training and validation data. For geothermal gradient, we evaluate on the Colombian observations held out for testing. Other rows use configured test partitions, so these samples differ from the application-specific benchmarks. Raw scores are not comparable across different units.}\label{tab:all-modality-scores}\\
\toprule
Modality & Metric & Units & $N$ & Score \\
\midrule
\endfirsthead
\multicolumn{5}{l}{\tablename\ \thetable\ (continued)}\\
\toprule
Modality & Metric & Units & $N$ & Score \\
\midrule
\endhead
\midrule
\multicolumn{5}{r}{Continued on next page}\\
\endfoot
\bottomrule
\endlastfoot
\texttt{ai\_\allowbreak agent\_\allowbreak permeability} & CRPS & $\log_{10}(\mathrm{m}^2)$ & 55,535 & 0.7396 \\
\texttt{ai\_\allowbreak agent\_\allowbreak porosity} & CRPS & fraction & 3,398 & 0.02599 \\
\texttt{alumina\_\allowbreak geochemistry} & CRPS & wt.\% & 14,736 & 2.654 \\
\texttt{amphibole\_\allowbreak alumina} & CRPS & wt.\% & 3,686 & 1.484 \\
\texttt{amphibole\_\allowbreak calcium\_\allowbreak oxide} & CRPS & wt.\% & 3,687 & 0.7571 \\
\texttt{amphibole\_\allowbreak magnesium\_\allowbreak oxide} & CRPS & wt.\% & 3,687 & 1.077 \\
\texttt{amphibole\_\allowbreak manganese\_\allowbreak oxide} & CRPS & wt.\% & 3,567 & 0.2293 \\
\texttt{amphibole\_\allowbreak mineral\_\allowbreak name} & Accuracy & \% & 4,142 & 85.80 \\
\end{longtable}
\endgroup

\begin{table}[htbp]
\centering
\small
\caption{TE performance on six benchmarks across the five checkpoints trained for FORCE well cross-validation. Checkpoint 1 is the main-text model. For filtered GEBCO, checkpoint 1 uses all 5,466,518 observations and checkpoints 2--5 use the same 100,000-observation sample. We report the mean and sample standard deviation of the five scores. For vertical heat flux, we retrained the reference model using our data split and evaluated all models on the same held-out measurements. Lower values indicate better performance.}
\label{tab:checkpoint-comparison}
\setlength{\tabcolsep}{2pt}
\begin{tabular*}{\linewidth}{@{\extracolsep{\fill}}lrrrrrrr@{}}
\toprule
 & \multicolumn{5}{c}{Checkpoint} & & \\
\cmidrule(lr){2-6}
Benchmark & 1 & 2 & 3 & 4 & 5 & Mean $\pm$ SD & Reference \\
\midrule
\shortstack[l]{Bottom-hole temperature\\MAE ($^\circ$C)} & \textbf{3.9} & \textbf{3.9} & \textbf{3.8} & \textbf{3.8} & \textbf{4.0} & 3.9 $\pm$ 0.1 & 6.4 \\
\shortstack[l]{Geothermal gradient\\MAE ($^\circ$C/km)} & \textbf{2.64} & \textbf{2.52} & \textbf{2.53} & 2.71 & \textbf{2.55} & 2.59 $\pm$ 0.08 & 2.68 \\
\shortstack[l]{Vertical heat flux\\RMSE (mW/m$^2$)} & \textbf{21.1} & \textbf{19.1} & \textbf{21.1} & \textbf{23.4} & \textbf{23.8} & 21.7 $\pm$ 1.9 & 26.3 \\
\shortstack[l]{Filtered GEBCO\\P60 error (m)} & \textbf{66} & \textbf{65} & \textbf{64} & \textbf{65} & \textbf{65} & 65 $\pm$ 1 & 79 \\
\shortstack[l]{Seamount summits\\P60 error (m)} & \textbf{18} & \textbf{25} & \textbf{22} & \textbf{34} & \textbf{27} & 25 $\pm$ 6 & 90 \\
\shortstack[l]{Ocean deeps\\P60 error (m)} & \textbf{95} & \textbf{97} & \textbf{90} & \textbf{95} & \textbf{89} & 93 $\pm$ 4 & 208 \\
\bottomrule
\end{tabular*}
\end{table}

\renewcommand{\thetable}{S\arabic{table}}

\begin{table}[htbp]
\centering
\caption{TE temperature MAE ($^{\circ}$C) under four context settings for 30,241 US test observations (lower is better). Same-well information includes temperature, geothermal gradient, heat flow, and thermal conductivity, with the query observation always withheld.}
\label{tab:geothermal-ablations}
\small
\renewcommand{\arraystretch}{1.18}
\begin{tabular}{lrr}
\toprule
& \multicolumn{2}{c}{Other test-set temperatures} \\
\cmidrule(lr){2-3}
Same-well observations & Withheld & Available \\
\midrule
Included & 3.9 & 3.6 \\
Excluded & 4.6 & 4.2 \\
\bottomrule
\end{tabular}
\end{table}

\begin{table}[htbp]
\centering
\caption{TE geothermal gradient MAE ($^{\circ}$C/km) under four context settings for 863 Colombian test observations (lower is better). Same-well information includes temperature, geothermal gradient, heat flow, and thermal conductivity, with the query observation always withheld.}
\label{tab:gradient-ablations}
\small
\renewcommand{\arraystretch}{1.18}
\begin{tabular}{lrr}
\toprule
& \multicolumn{2}{c}{Other test-set geothermal gradients} \\
\cmidrule(lr){2-3}
Same-well observations & Withheld & Available \\
\midrule
Included & 2.64 & 2.59 \\
Excluded & 2.64 & 2.59 \\
\bottomrule
\end{tabular}
\end{table}

\begin{table}[htbp]
\centering
\caption{TE heat flow RMSE (mW/m$^2$) under four context settings for 122 African test observations (lower is better). Same-well information includes temperature, geothermal gradient, heat flow, and thermal conductivity, with the query observation always withheld.}
\label{tab:heat-flow-ablations}
\small
\renewcommand{\arraystretch}{1.18}
\begin{tabular}{lrr}
\toprule
& \multicolumn{2}{c}{Other test-set heat-flow measurements} \\
\cmidrule(lr){2-3}
Same-well observations & Withheld & Available \\
\midrule
Included & 21.1 & 20.0 \\
Excluded & 21.6 & 20.3 \\
\bottomrule
\end{tabular}
\end{table}